\documentclass[letterpaper, 10 pt, conference]{ieeeconf}  

\IEEEoverridecommandlockouts                              

\makeatletter
\let\NAT@parse\undefined
\makeatother
\usepackage[numbers,sort&compress]{natbib}

\usepackage[pdftex]{graphicx}
\usepackage{amsmath}
\usepackage{amssymb}  
\usepackage{subcaption}
\usepackage{multirow}
\usepackage{array,booktabs}
\usepackage{diagbox}
\usepackage{balance}
\usepackage{xspace}
\usepackage{algorithm}
\usepackage{algpseudocode}
\usepackage{adjustbox}
\usepackage{romannum}

\usepackage[final]{hyperref}
\hypersetup{
 colorlinks=true,
 linkcolor=blue,
 filecolor=magenta,
 urlcolor=blue,
 citecolor=black
}
\usepackage{cleveref}
\crefname{figure}{Fig.}{Figs.}
\Crefname{figure}{Fig.}{Figs.}
\usepackage[font=small]{caption}
\usepackage{rpm_SIunits}
\usepackage{rpm_acronyms}
\usepackage{rpm_math}
\usepackage{rpm_misc}
\usepackage{bbm}

\usepackage{textcomp}

\usepackage{soul,color}
\usepackage{lipsum}
\usepackage{dsfont}

\usepackage{xcolor}
\usepackage{colortbl}

\newcommand{\arm}[1]{\textsf{#1}}   

\usepackage{amssymb}
\usepackage{pifont}
\usepackage{tikz} 
\usepackage{subcaption}
\usepackage{caption}
\title{\LARGE \bf WOLF: Monocular Visual-Wheel Odometry with SE(3)-Lifted Wheel Motion using Foundation Model-based Ground Surface Estimation}     

\author{Hyunho Song$^{1\dagger}$, Hanjun Kim$^{2\dagger}$, Minwoo Jung$^{2}$ and Ayoung Kim$^{2*}$
\thanks{$^\dagger$Equal contribution, $^*$Corresponding author.}%
\thanks{$^{1}$H. Song is with the Dept. of Future Automotive Mobility, SNU, Seoul, S. Korea {\tt\small hun1021405@snu.ac.kr}}%
\thanks{$^{2}$H. Kim, M. Jung and A. Kim are with the Dept. of Mechanical Engineering, SNU, Seoul, S. Korea {\tt\small [hanjun815, moonshot, ayoungk]@snu.ac.kr}}
}

\begin{document}

\maketitle
\thispagestyle{empty}
\pagestyle{empty}

\begin{abstract}
Wheel encoders provide ground vehicles with direct measurement of forward travel and yaw, but not of roll and pitch. This missing rotation accumulates as vertical drift when the supporting-surface orientation changes along the path. However, existing methods rely on an assumed or trajectory-derived surface rather than a measured one. In both cases, the wheel integration ignores the terrain the vehicle traverses, and the vertical drift remains. To tackle this limitation, we present WOLF, a monocular visual-wheel odometry system that incorporates the observed ground surface into wheel preintegration. A monocular metric-depth foundation model provides a ground observation at each keyframe.
WOLF represents these observations as a ground-normal field along the traveled path and uses its path derivative to lift each $\mathrm{SE}(2)$ wheel increment to $\mathrm{SE}(3)$.
In controlled comparisons using the same frontend and estimator, WOLF reduces the mean RPE$_z$ by 18.3\% on the Complex Urban urban subset, relative to the best alternative configurations. Across two public datasets, it also achieves the lowest translational error among the evaluated VIO and VIWO systems while operating in real time.
The source code is available at \href{https://github.com/Hyunho111/WOLF}{https://github.com/Hyunho111/WOLF}.
\end{abstract}
\section{Introduction}

 Accurate localization is essential for autonomous driving in urban canyons, tunnels, and indoor parking. In such environments, wheel encoders can provide ground vehicles a direct measurement of forward travel and yaw in metric scale and remain informative at low speed and during stops. However, this measurement is an $\mathrm{SE}(2)$ increment on the supporting surface without roll and pitch information. Integrating such increments under a planar assumption leaves the missing rotation to accumulate as vertical drift. As this rotation is kinematically coupled to the orientation of the supporting surface, lifting a wheel increment to $\mathrm{SE}(3)$ requires how the surface orientation changes along the traveled path.

\begin{figure}[t!]
    \centering
    \includegraphics[trim=5cm 5.3cm 5cm 4.9cm, clip, width=0.97\columnwidth]{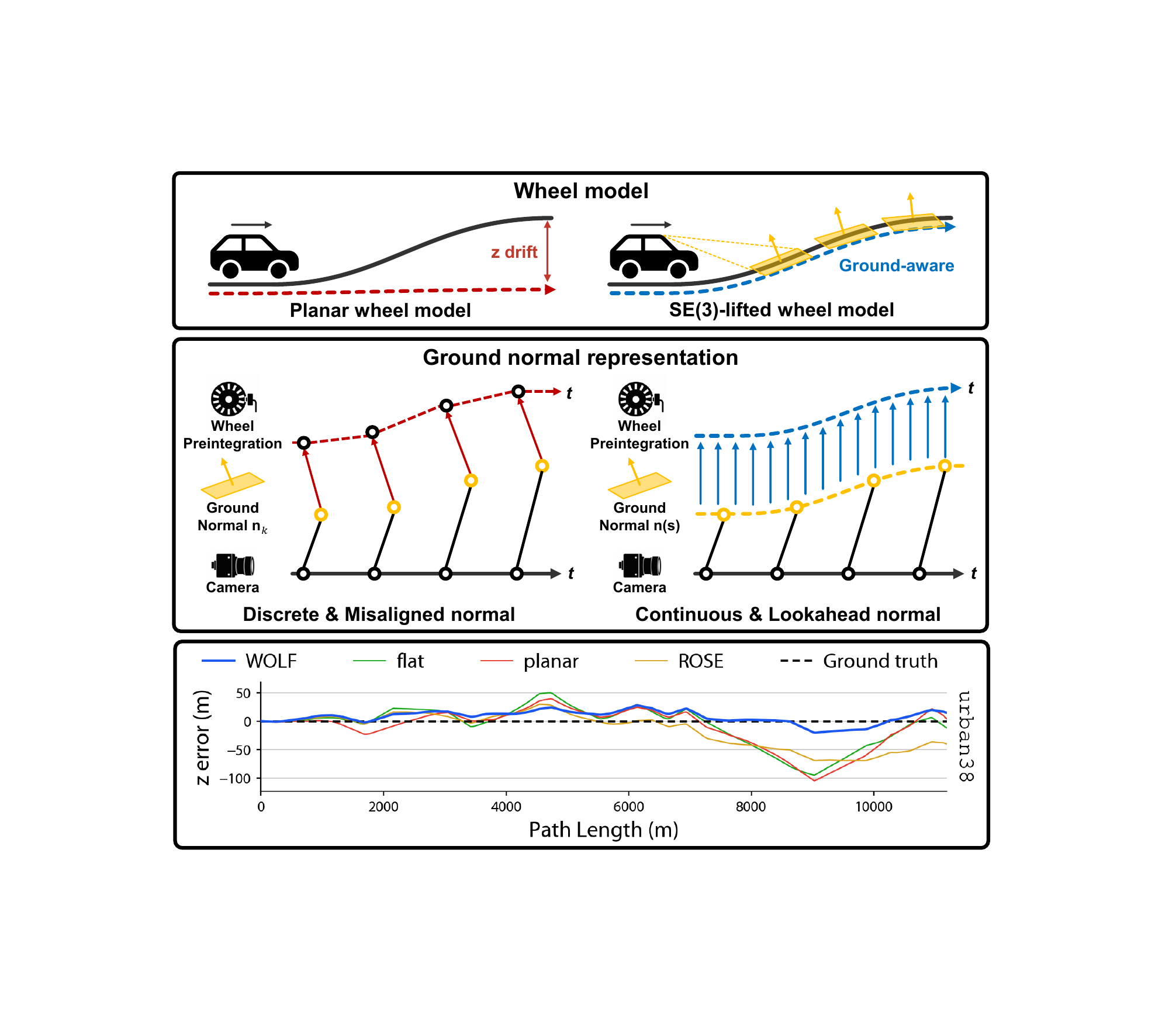}
    \vspace{-1.5mm}
    \caption{
    \textbf{Top.} Our $\mathrm{SE}(3)$-lifted wheel preintegration enables ground-aware motion modeling, whereas the planar wheel model accumulates $z$-axis error as the terrain slope changes. \textbf{Middle.} 
    A continuous ground-normal spline interpolates sparse observations of the ground ahead of the vehicle to estimate surface normals at wheel locations.
    \textbf{Bottom.} WOLF reduces $z$-axis error by combining $\mathrm{SE}(3)$-lifted wheel modeling with a continuous ground-normal representation.
    }
    \label{fig:overview}
    \vspace{-5mm}
\end{figure}

Existing pose estimators for ground vehicles have addressed this quantity in two ways. The first group substitutes the surface rather than measuring it, using a fixed plane~\cite{zheng2018odometry,zheng2019visual}, a statistical attitude prior~\cite{potokar2024robust}, or a surface derived from the estimated trajectory~\cite{zhang2021pose}. 
Such approximations bias pose estimates when they disagree with the terrain.
In addition, the trajectory-derived surface is built from the estimate it should constrain. The second group measures the ground with a camera~\cite{zhou2022visual,li2025lg,zhou2024ground} but uses these measurements only to constrain poses or landmarks, leaving the wheel measurement planar.
Therefore, the observed ground surface must be incorporated into the wheel integration itself.

Such ground-surface observations can be obtained from monocular images using a metric-depth foundation model~\cite{hu2024metric3d}. Their incorporation into wheel integration, however, requires resolving both spatial and temporal misalignments.
First, spatially, the camera observes the ground ahead of the vehicle, whereas the wheel integrates at its own location. 
The observed geometry must therefore be associated with the locations subsequently traversed by the wheel.
Second, temporally, obtaining metric-depth estimates at every frame is computationally impractical for real-time operation. Restricting inference to selected keyframes reduces this burden, but makes the ground observations too sparse to provide the surface orientation at every encoder sample.
In this regard, representing the observed ground surface continuously along the traveled arc length addresses both misalignments, allowing high-rate wheel measurements to query the surface orientation at the corresponding location.

In this paper, we present WOLF, a monocular Visual-\underline{W}heel \underline{O}dometry with $\mathrm{SE}(3)$-\underline{L}ifted Wheel Motion using \underline{F}oundation Model-based Ground Surface Estimation. As illustrated in \Cref{fig:overview}, WOLF represents the ground normal as a B-spline field over the traveled arc length. To resolve the spatial misalignment, a look-ahead association places each observation at the arc length where the wheel reaches the observed ground. To resolve the temporal misalignment, the continuity of the field supplies the orientation rate at every wheel encoder sample. With the path derivative of this field, WOLF lifts each $\mathrm{SE}(2)$ wheel increment into an $\mathrm{SE}(3)$ motion constraint. The wheel prediction is therefore a function of the measured terrain.
Across the public datasets, WOLF achieves the lowest translational error among the evaluated VIO and VIWO systems while operating in real time. We further compare wheel-and-ground configurations within a common estimator and frontend. In this comparison, WOLF reduces mean vertical error across multiple datasets, showing that ground-aware wheel integration improves accuracy.


The main contributions of this work are as follows:
\begin{itemize}
    \item We present a monocular visual-wheel odometry system that lifts wheel motion to $\mathrm{SE}(3)$ using a ground surface observed by a metric-depth foundation model.
    \item We propose a novel B-spline-based ground-normal representation. Parameterized by traveled arc length, the B-spline field provides the orientation rate at the location corresponding to each wheel-encoder sample.
    \item We introduce a look-ahead association that resolves the spatial and temporal misalignment between the camera observation and the wheel integration. In addition, our normal and contact residuals provide roll, pitch, and height constraints that suppress vertical drift.
    \item 
    WOLF is evaluated against \ac{SOTA} methods on two public datasets with different wheel encoders. Controlled comparisons and end-to-end evaluations demonstrate the benefit of ground-aware lifting, competitive accuracy, and real-time operation.
    We will open-source the code for the robotics community.
\end{itemize}

\section{Related Work}
\label{sec:relatedwork}
\subsection{Modeled Ground Surface}
Wheel encoders provide metric forward motion and yaw, but lifting these measurements to three dimensions requires the supporting surface orientation. Most existing methods address this missing information by assuming planar motion. Under indoor conditions, where this assumption is often valid, SE2CLAM~\cite{zheng2018odometry} constrains $\mathrm{SE}(3)$ poses to a fixed plane, SE2LAM~\cite{zheng2019visual} directly parameterizes poses on $\mathrm{SE}(2)$, and RVWO~\cite{mahmoud2023rvwo} adds a planar wheel factor to ORB-SLAM3.
Outdoor systems often soften rather than discard the planar assumption. VINS on Wheels~\cite{wu2017vins} imposes a planar constraint with uncertainty, while L-VIWO~\cite{zhao2024viwo} and PL-VIWO~\cite{zhang2025pl} retain planar wheel models and incorporate structural features to stabilize tracking. \citet{reginald2025viwo} similarly preserve the planar model while learning a correction for wheel slip. 
ROSE~\cite{potokar2024robust} allows the surface orientation to vary across preintegration windows by constraining roll and pitch rates within each window.
Nevertheless, these approaches prescribe rather than measure the ground surface, leaving vertical motion and attitude to priors or other sensors.
Treating the surface as a state, \citet{zhang2021pose} model the local ground as a quadratic manifold for closed-form integration of wheel measurements into $\mathrm{SE}(3)$ motion.
However, the manifold is inferred from the trajectory it constrains, without independent terrain observations.
Our wheel factor adopts the same integration but constrains the manifold with an exteroceptive surface measurement.


\subsection{Observed Ground Surface}
A separate line of work directly observes the ground but differs from WOLF in how and when these observations enter estimation.
\citet{zhou2022visual} fit local planes to stereo features extracted from segmented road regions and optimize their normals as landmarks in bundle adjustment. LG-VIWO~\cite{li2025lg} fits a per-frame plane to depth observations to constrain the observing pose, whereas Ground-VIO~\cite{zhou2024ground} estimates vehicle-centered camera-ground geometry online to constrain ground-landmark depths. In all three approaches, ground observations constrain states without affecting the motion model; WOLF instead incorporates measured terrain directly into wheel preintegration. The methods also differ in how observations are associated across time. LG-VIWO and Ground-VIO constrain only the observing pose or landmark depths, whereas \citet{zhou2022visual} associate planes with later poses based on map proximity. 
WOLF instead uses traveled arc length to select the later pose at which the wheels reach the observed surface. An auxiliary cross-time contact residual ties its contact point to the plane observed at the source pose.

\section{Method}
\label{sec:method}

\begin{figure*}[t!]
    \centering
    \includegraphics[page=1, width=0.99\textwidth]{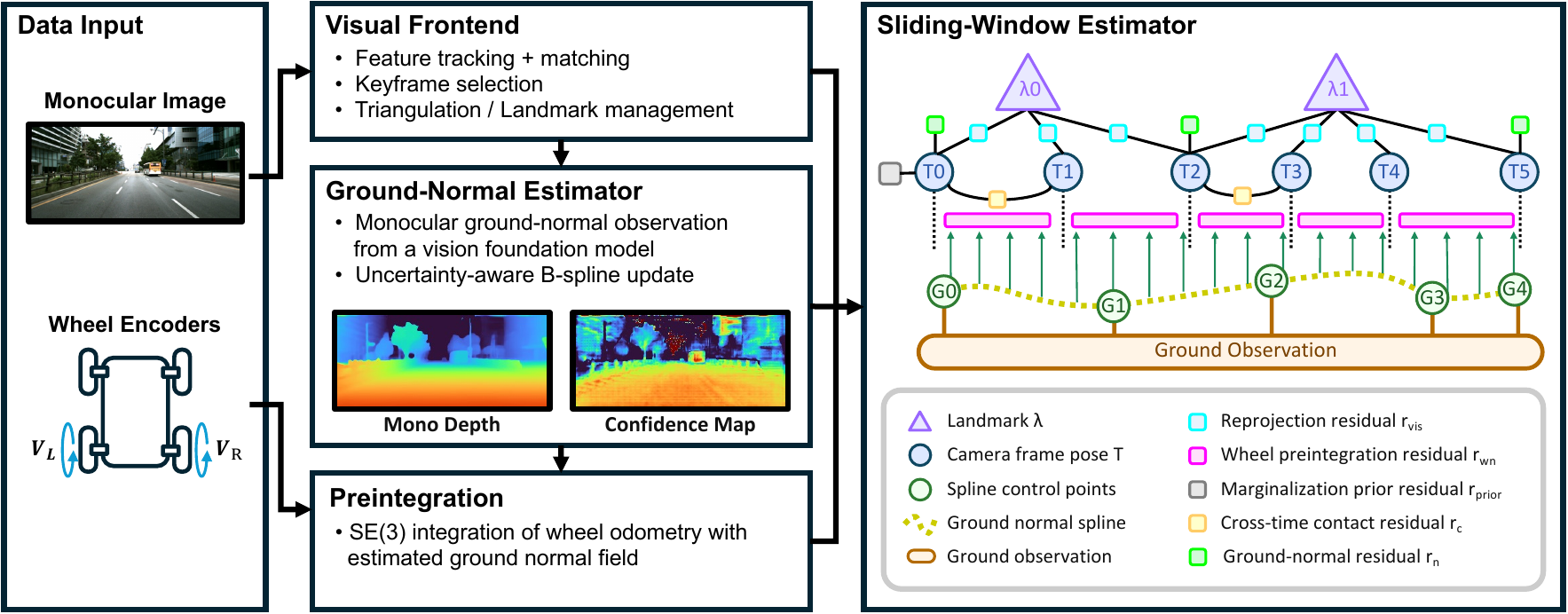}
    \vspace{-1mm}
    \caption{The pipeline of WOLF. The ground-normal field estimator obtains a ground observation at each keyframe from a monocular metric-depth foundation model and constrains the B-spline field. Wheel preintegration lifts each $\mathrm{SE}(2)$ wheel increment to $\mathrm{SE}(3)$ with the ground-normal field. The sliding-window estimator optimizes poses, visual landmarks, and field control points.}
    \label{fig:pipeline}
    \vspace{-6mm}
\end{figure*}

As illustrated in \figref{fig:pipeline}, WOLF consists of a visual frontend, a ground-normal field estimator, $\mathrm{SE}(3)$ wheel preintegration, and a sliding-window estimator. Ground observations from the monocular metric-depth foundation model constrain the B-spline ground-normal field used in wheel preintegration. The sliding-window estimator jointly optimizes body poses, visual landmarks, and field control points.


\subsection{State Definition and Notation}
\label{sec:method_problem}
The active state comprises the poses, landmarks,
and the control-point parameters of the ground-normal spline:
\begingroup
\addtolength{\abovedisplayskip}{-0.5mm}
\addtolength{\belowdisplayskip}{-0.5mm}
\addtolength{\abovedisplayshortskip}{-0.5mm}
\addtolength{\belowdisplayshortskip}{-0.5mm}
\begin{equation}
\small
\label{eq:variables_state}
\mathcal{X}
=
\left\{
    \left(R_{WB_k},\,p_{WB_k}\right)
\right\}_{k\in\mathcal{K}}
\cup
\left\{\lambda_\ell\right\}_{\ell\in\mathcal{L}}
\cup
\left\{
    \left(a_m,\,b_m\right)
\right\}_{m\in\mathcal{C}} .
\end{equation}
\endgroup
Here, $R_{WB_k}\in\mathrm{SO}(3)$ and $p_{WB_k}\in\mathbb{R}^3$ denote the orientation and position of the body frame $B_k$ in the fixed world frame $W$. The sets $\mathcal{K}$, $\mathcal{L}$, and $\mathcal{C}$ index the active frames, visual landmarks, and spline control points, respectively, while $\lambda_\ell$ parameterizes landmark $\ell$. Each control point $m$ parameterizes the grade $a_m$ and camber $b_m$ of the ground-normal field defined in \Cref{sec:field}. Throughout, $s$ denotes traveled arc length, $\mathbf e_1,\mathbf e_2,\mathbf e_3$ the standard basis vectors, $E=[-\mathbf e_2,\ \mathbf e_1]^\top\in\mathbb R^{2\times3}$, $R_z(\cdot)$ a rotation about the vertical axis, $\|\cdot\|_{\Sigma^{-1}}$ the Mahalanobis norm induced by $\Sigma^{-1}$, and $\operatorname{Log}(\cdot)$ the logarithm map on $\mathrm{SO}(3)$.

\subsection{Yaw-Aligned Ground-Normal Field}
\label{sec:field}
We model the ground normal as a continuous field parameterized by traveled arc length. Under a world-frame parameterization, a fixed perturbation of the ground normal induces heading-dependent roll and pitch components as the vehicle heading changes. To remove this dependence, we express the field in a yaw-aligned path frame~\cite{svacha2019inertial}. At arc length $s$, the path frame $F(s)$ has its $z$-axis aligned with the world vertical and its $x$-axis aligned with the horizontal vehicle heading $\psi(s)$, such that $R_{WF}(s)=R_z(\psi(s))$. In this frame, we parameterize the field using the grade $a(s)$ and camber $b(s)$, which describe the longitudinal and lateral slopes, respectively. Both are modeled using locally supported cubic B-spline basis functions $B_m(s)$:
\addtolength{\abovedisplayskip}{-0.8mm}
\addtolength{\belowdisplayskip}{-0.8mm}
\addtolength{\abovedisplayshortskip}{-0.8mm}
\addtolength{\belowdisplayshortskip}{-0.8mm}
\begin{equation}
\small
    \bigl(a(s),\,b(s)\bigr)
    = \sum_m B_m(s)\,(a_m,\,b_m).
    \label{eq:gn_field_raw}
\end{equation}
\normalsize
Then, the corresponding unit normal is expressed in the path and world frames as
\addtolength{\abovedisplayskip}{-0.5mm}
\addtolength{\belowdisplayskip}{-0.5mm}
\addtolength{\abovedisplayshortskip}{-0.5mm}
\addtolength{\belowdisplayshortskip}{-0.5mm}
\begin{equation}
\small
n_F(s)=\frac{[-a(s),-b(s),1]^\top}
{\left\|[-a(s),-b(s),1]^\top\right\|},
\,
n^{W}(s)=R_z\bigl(\psi(s)\bigr)n_F(s).
\label{eq:gn_field_unit}
\end{equation}
\normalsize


To suppress sudden changes in the ground-normal field and mitigate vertical drift in the absence of ground observations, we regularize the field control points with two priors.
First, a second-order difference prior on $\mathbf c_m=[a_m,b_m]^\top$ encourages smooth variation in grade and camber,
\addtolength{\abovedisplayskip}{-0.5mm}
\addtolength{\belowdisplayskip}{-0.5mm}
\addtolength{\abovedisplayshortskip}{-0.5mm}
\addtolength{\belowdisplayshortskip}{-0.5mm}
\begin{equation}
\small
    r_{\mathrm{sm},m}
    = \sqrt{w_{\mathrm{sm}}}\,
      \bigl(\mathbf c_{m-1}-2\mathbf c_m+\mathbf c_{m+1}\bigr)
    \in \mathbb{R}^2,
    \label{eq:smoothness}
\end{equation}
\normalsize
where $w_{\mathrm{sm}}$ is the smoothness weight.
Second, we apply a weak zero-mean prior $r_{\mathrm{mag},m}=\mathbf c_m/\sigma_{\mathrm{mag}}$ to each control point.
This prior encourages grade and camber to remain near zero where no ground observation constrains them.
The field is jointly constrained by these priors, the wheel factor, and the ground observations introduced in Section~\ref{sec:mono_ground_normal_observation}.

\subsection{Ground Observations from a Depth Patch}
\label{sec:mono_ground_normal_observation}

\begin{figure}[t!]
    \centering
    \includegraphics[width=\columnwidth]{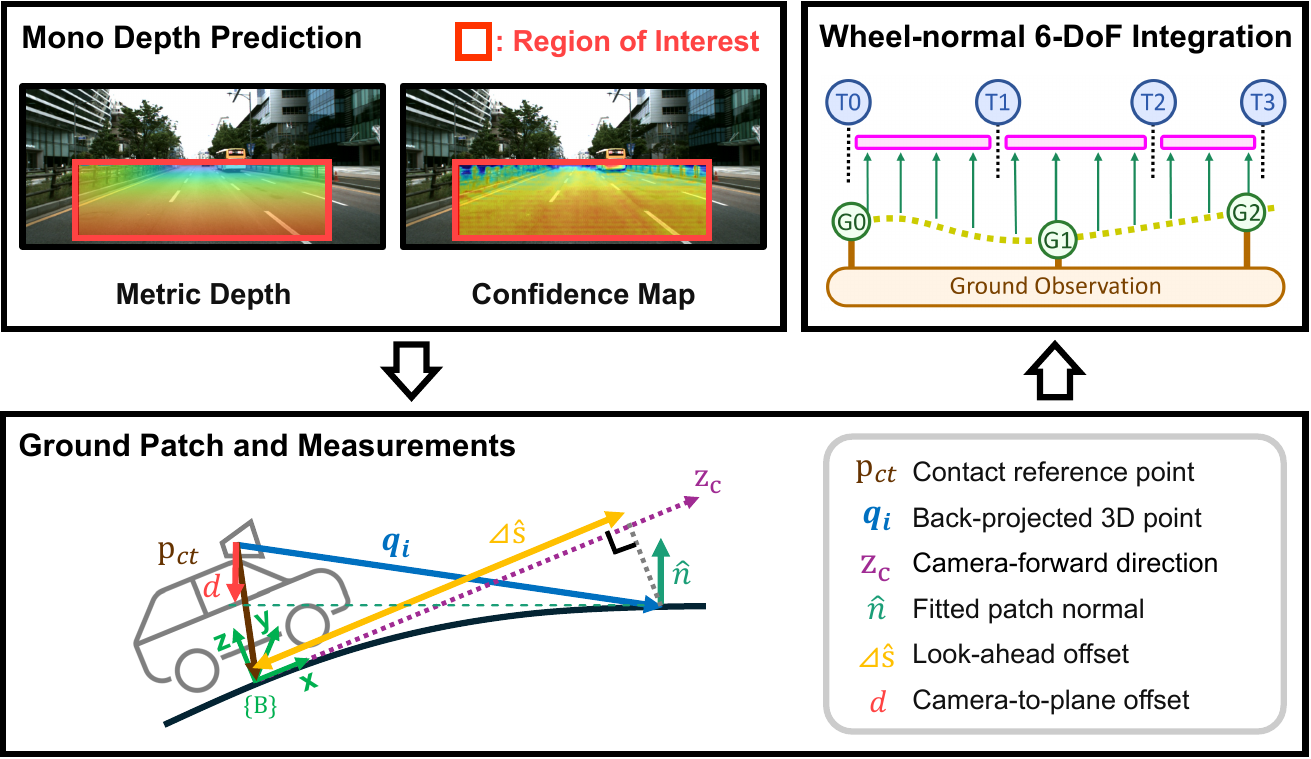}
    \vspace{-5mm}
    \caption{
    A height-gated patch of monocular metric depth yields the fitted normal $\hat{\mathbf n}$, the look-ahead offset $\Delta\hat s$ along $\mathbf z_C$, and the camera-to-plane offset $d$, each with its variance.}
    \label{fig:spline}
    \vspace{-7mm}
\end{figure}

We extract three observations from each depth patch: the patch normal, look-ahead offset, and plane offset, as illustrated in \Cref{fig:spline}. These observations constrain the ground-normal field and the vehicle's contact with the observed plane. Unless stated otherwise, all quantities are expressed in the camera frame $C$. First, the unit patch normal $\hat{\mathbf n}$ is obtained by fitting a plane to selected 3-D points with outlier rejection. At each keyframe, a metric-depth foundation model~\cite{hu2024metric3d} predicts the per-pixel $z$-depth $z_i$ and its confidence. After compensating for the model's canonical focal length, we convert $z_i$ into the metric distance $D_i$ along the unit camera ray $\mathbf r_i$, yielding the 3-D point $q_i=D_i\mathbf r_i$. Using the camera mounting height $h_{\mathrm{cam}}$, we select candidate ground points from the ground \ac{ROI} $\mathcal R$:
\addtolength{\abovedisplayskip}{1mm}
\addtolength{\belowdisplayskip}{1mm}
\addtolength{\abovedisplayshortskip}{1mm}
\addtolength{\belowdisplayshortskip}{1mm}
\begin{equation}
\small
    \mathcal P
    =
    \left\{
        q_i:\;
        i\in\mathcal R,\;
        \left|
            \mathbf n_{\mathrm{ref}}^\top q_i
            + h_{\mathrm{cam}}
        \right|
        \leq \tau_h
    \right\},
    \label{eq:height_gated_point_set}
\end{equation}
\normalsize
where $\mathbf n_{\mathrm{ref}}$ is the body-up unit vector expressed in the camera frame, and $\tau_h$ denotes the allowed deviation from the reference plane. For each point $q_i\in\mathcal P$, we convert the inferred confidence to a ray-distance standard deviation $\sigma_{D_i}$, with a depth-proportional lower bound, following MP-SfM~\cite{pataki2025mp}.
We further estimate the covariance of the fitted normal along the camera-forward direction projected onto the plane and the orthogonal direction  within the plane.
We express the resulting normal covariance $\boldsymbol\Sigma_{\hat{\mathbf n}}\in\mathbb R^{2\times2}$ in an orthonormal tangent basis $U_{\hat n}\in\mathbb R^{3\times2}$ at $\hat{\mathbf n}$.

Next, we estimate the look-ahead offset relative to the wheelbase midpoint $p_{\mathrm{ct}}$, which serves as the ground-contact reference.
For each retained plane inlier $q_i$, its offset along the camera-forward unit vector $\mathbf z_C=[0,0,1]^\top$ is $\delta_i=\mathbf z_C^\top(q_i-p_{\mathrm{ct}})$.
Propagating depth uncertainty yields the variance of each offset $\sigma^2_{\delta_i}=(\mathbf z_C^\top\mathbf r_i)^2\sigma^2_{D_i}$. We then compute the normalized inverse-variance weights $\bar w_i=\sigma_{\delta_i}^{-2}/\sum_{j}\sigma_{\delta_{j}}^{-2}$ and aggregate the offsets into the look-ahead measurement:
\addtolength{\abovedisplayskip}{-1mm}
\addtolength{\belowdisplayskip}{-1mm}
\addtolength{\abovedisplayshortskip}{-1mm}
\addtolength{\belowdisplayshortskip}{-1mm}
\begin{equation}
\small
\begin{aligned}
\Delta\hat s
&=\sum_i \bar w_i\delta_i,\\
\sigma^2_{\Delta\hat s}
&= \sum_i \bar w_i^2\sigma^2_{\delta_i}
+\sum_i \bar w_i(\delta_i-\Delta\hat s)^2+\sigma^2_{s,\min}.
\end{aligned}
\label{eq:lookahead_aggregation}
\end{equation}
\normalsize
The three variance terms correspond to depth uncertainty, projected-point spread, and the lower bound, respectively.
Although $\Delta\hat s$ approximates arc length by camera-forward displacement, the resulting look-ahead association is reasonable for road driving because nonholonomic vehicle kinematics and the forward ROI limit lateral mismatch.

Finally, we estimate the plane offset. For each plane inlier $q_i$, its coordinate along the fitted normal is $h_i=\hat{\mathbf n}^{\top}q_i$, with depth-induced variance $\sigma^2_{h_i}=(\hat{\mathbf n}^{\top}\mathbf r_i)^2\sigma^2_{D_i}$. Using normalized inverse-variance weights $\bar u_i=\sigma_{h_i}^{-2}/\sum_j\sigma_{h_j}^{-2}$, we compute the weighted centroid $\bar q=\sum_i\bar u_iq_i$ and the plane offset $d=-\hat{\mathbf n}^{\top}\bar q$.
Its variance combines depth uncertainty, propagated normal covariance, and the spread of point-to-plane distances, with a lower bound $\sigma^2_{d,\min}$:
\begin{equation}
\small
\sigma_d^2=\sum\nolimits_i\bar u_i^2\sigma^2_{h_i}
+\bar q^{\top}U_{\hat n}\boldsymbol\Sigma_{\hat{\mathbf n}}U_{\hat n}^{\top}\bar q
+\sum\nolimits_i\bar u_i(h_i+d)^2+\sigma^2_{d,\min}.
\label{eq:plane_offset_variance}
\end{equation}
\normalsize

The normal residual constrains the ground-normal field at the observed look-ahead location. At keyframe $k$, we evaluate the field at $\hat s_{\mathrm{obs},k}=s_k+\Delta\hat s_k$, where $\Delta\hat s_k$ approximates the arc-length offset from the ground-contact reference to the observed patch.
Let $(R_{WC_k},p_{WC_k})$ denote the camera pose in $W$.
We rotate the predicted field normal into the camera frame and project its difference from the observed normal onto the tangent basis $U_{\hat n_k}$, yielding the normal residual:
\begin{equation}
\small
    r_{\mathrm n,k}
    =
    U_{\hat n_k}^{\top}
    \left(
        R_{WC_k}^\top n^{W}(\hat s_{\mathrm{obs},k})
        - \hat{\mathbf n}_k
    \right)
    \in\mathbb R^2.
    \label{eq:r_nk}
\end{equation}
\normalsize
\noindent
The corresponding covariance incorporates look-ahead variance propagated through $J_{s,k}=\partial r_{\mathrm n,k}/\partial s$:
\begin{equation}
\small
    \boldsymbol\Sigma_{r,k}
    =
    \boldsymbol\Sigma_{\hat{\mathbf n},k}
    + J_{s,k}\,\sigma^2_{\Delta\hat s,k}\,J_{s,k}^{\top}
    + \sigma^2_{r,\min}I_2.
    \label{eq:rn_cov}
\end{equation}
\normalsize

The contact residual constrains the ground-contact reference at a later pose to lie on the observed plane.
For the plane observed at keyframe $k$, we select pose $j_k$ at which the accumulated travel from $k$ reaches $\Delta\hat s_k$.
With $\hat{\mathbf n}_k^{W}=R_{WC_k}\hat{\mathbf n}_k$, the signed point-to-plane residual is
\begin{equation}
\small
    r_{\mathrm c,k}
    =
    (\hat{\mathbf n}_k^{W})^\top
    \left(
        p_{\mathrm{ct},j_k}^{W}-p_{WC_k}
    \right)
    + d_k
    \in\mathbb R.
    \label{eq:contact}
\end{equation}
\normalsize
We weight this residual by $w_{\mathrm c,k}=[\max(\sigma_{d,k}^2,\sigma_{\mathrm c,\min}^2)]^{-1}$.

\subsection{$\mathrm{SE}(3)$ Wheel Preintegration on the Field}
\label{sec:wheel_preintegration}
Assuming that the body up-axis follows the ground normal, the wheel lift converts its spatial variation into roll-pitch angular velocity. With curvature $\kappa(s)=d\psi/ds$, differentiating the world-frame normal~\eqref{eq:gn_field_unit} along the path gives
\begin{equation}
\small
\frac{dn^{W}}{ds}
=
R_z\big(\psi(s)\big)
\left(
\frac{dn_F}{ds}
+
\kappa(s)\,\mathbf e_3\times n_F(s)
\right).
\label{eq:gn_world_derivative}
\end{equation}
\normalsize
We write the body orientation as $R_{WB}=R_{WF}R_{FB}$, where $R_{FB}$ describes the body tilt relative to the path frame.
With the forward speed $v=ds/dt$, the roll and pitch rates are
\begin{equation}
\small
\omega_{xy}
= v E R_{FB}^{\top}
\left(
\frac{dn_F}{ds}
+\kappa\,\mathbf e_3\times n_F
\right).
\label{eq:path_frame_wheel_lift}
\end{equation}
\normalsize
With the encoder yaw rate $\omega_z$, the body twist combines the translational velocity $[v,0,0]^\top$ and angular velocity $\omega^{B}=[\omega_{xy}^\top,\ \omega_z]^\top$. We evaluate the field at each encoder sample and preintegrate the resulting body twists on the manifold to obtain $\Delta\hat R_{ij}$ and $\Delta\hat p_{ij}$~\cite{zhang2021pose}. 
During optimization, these increments are updated to first order in $R_{WB_i}$ and the active field control points, and re-integrated after large changes. The resulting 6-D relative-pose residual is
\begin{equation}
\small
r_{\mathrm{wn},ij}
=
\begin{bmatrix}
R_{WB_i}^\top(p_{WB_j}-p_{WB_i})-\Delta\hat p_{ij}\\
\operatorname{Log}\!\left(\Delta\hat R_{ij}^{-1}R_{WB_i}^\top R_{WB_j}\right)
\end{bmatrix}\in\mathbb{R}^{6}.
\label{eq:wn_residual}
\end{equation}
\normalsize
Each link uses $\boldsymbol\Sigma_{\mathrm{wn},ij}$ from encoder noise, inflated by a fixed control-point variance for spline approximation error. This inflation does not reuse the estimated control-point covariance and only reduces the link information.

\subsection{Sliding-Window Optimization}
\label{sec:optimization}
We jointly optimize factors as follows:
\begingroup
\small
\addtolength{\abovedisplayskip}{-0.5mm}
\addtolength{\belowdisplayskip}{-0.5mm}
\addtolength{\abovedisplayshortskip}{-0.5mm}
\addtolength{\belowdisplayshortskip}{-0.5mm}
\addtolength{\belowdisplayskip}{1.5mm}
\begin{align}
\Phi(\mathcal{X})
={}&\sum_{(i,\ell)\in\mathcal O}
\rho_{\mathrm{vis}}\!\left(
\|r_{\mathrm{vis}}^{i,\ell}\|_{\boldsymbol\Sigma_{\mathrm{vis}}^{-1}}^2
\right)
+\sum_{k\in\mathcal K_{\mathrm n}}
\rho_{\mathrm n}\!\left(
\|r_{\mathrm n,k}\|_{\boldsymbol\Sigma_{r,k}^{-1}}^2
\right)
\notag\\
&+\sum_{(i,j)\in\mathcal E}
\|r_{\mathrm{wn},ij}\|_{\boldsymbol\Sigma_{\mathrm{wn},ij}^{-1}}^2
+\sum_{k\in\mathcal K_{\mathrm c}}
\rho_{\mathrm c}\!\left(w_{\mathrm c,k}r_{\mathrm c,k}^2\right)
\label{eq:objective}\\
&+\sum_{m\in\mathcal C_{\mathrm{sm}}}\|r_{\mathrm{sm},m}\|^2
+\sum_{m\in\mathcal C}\|r_{\mathrm{mag},m}\|^2
+\|r_{\mathrm{prior}}\|^2.
\notag
\end{align}
\endgroup
Here $\mathcal K_{\mathrm n}$, $\mathcal K_{\mathrm c}$, and $\mathcal C_{\mathrm{sm}}$ index active factors, $\rho_{\mathrm{vis}}$, $\rho_{\mathrm n}$, and $\rho_{\mathrm c}$ are Cauchy losses, $r_{\mathrm{vis}}$ is the monocular reprojection residual of~\cite{leutenegger2022okvis2}, and $r_{\mathrm{prior}}$ is the marginalization prior. 
The fixed-size window jointly optimizes poses, landmarks, and overlapping field control points, while variables leaving the window are marginalized into a Schur-complement prior.

\begin{table*}[t!]
\centering
\caption{Evaluation Results in Urban Sequences of Complex Urban Dataset (\colorbox[HTML]{def3e6}{\textbf{Bold}}: Best, \colorbox[HTML]{ecf8f1}{\underline{Underline}}: Second-Best).
}
\vspace{-1.5mm}
\label{tab:urban}
\resizebox{\textwidth}{!}{%
\begin{tabular}{c|l|cc|cc|cc|cc|cc|cc|cc}
\toprule
 & \multirow{2}{*}{Methods} &
  \multicolumn{2}{c|}{\texttt{urban26} (4.0km)} &
  \multicolumn{2}{c|}{\texttt{urban27} (5.4km)} &
  \multicolumn{2}{c|}{\texttt{urban29} (3.6km)} &
  \multicolumn{2}{c|}{\texttt{urban30} (6.0km)} &
  \multicolumn{2}{c|}{\texttt{urban32} (7.1km)} &
  \multicolumn{2}{c|}{\texttt{urban33} (7.6km)} &
  \multicolumn{2}{c}{\texttt{urban38} (11.4km)}
  \\
 &  &
  APE$_t$ & APE$_r$ &
  APE$_t$ & APE$_r$ &
  APE$_t$ & APE$_r$ &
  APE$_t$ & APE$_r$ &
  APE$_t$ & APE$_r$ &
  APE$_t$ & APE$_r$ &
  APE$_t$ & APE$_r$ \\ \midrule
\multirow{4}{*}{VIO}
  & VINS-Mono~\cite{qin2018vins} & 35.43 & 3.58 & 151.34 & 7.04 & - & - & 110.40 & 7.35 & 74.24 & \cellcolor[HTML]{ecf8f1}\underline{5.90} & - & - & 170.39 & 8.40 \\
  & PL-VINS~\cite{fu2020pl} & - & - & - & - & - & - & - & - & 154.41 & 8.83 & 134.07 & 7.38 & 284.88 & 18.03 \\
  & OpenVINS~\cite{geneva2020openvins} & - & - & - & - & - & - & 82.41 & 4.51 & - & - & - & - & - & - \\
  & OKVIS2~\cite{leutenegger2022okvis2} & 198.50 & \cellcolor[HTML]{ecf8f1}\underline{2.03} & - & - & - & - & 85.04 & \cellcolor[HTML]{ecf8f1}\underline{1.84} & - & - & - & - & - & - \\ \midrule
\multirow{3}{*}{VIWO}
  & VIW-Fusion~\cite{ztd2021viwo} & \cellcolor[HTML]{ecf8f1}\underline{23.86} & 3.31 & 124.01 & 32.35 & \cellcolor[HTML]{ecf8f1}\underline{42.26} & \cellcolor[HTML]{ecf8f1}\underline{4.70} & \cellcolor[HTML]{ecf8f1}\underline{40.72} & 5.56 & 86.11 & 7.03 & 127.52 & 16.63 & - & - \\
  & MINS-Mono~\cite{lee2025mins} & 34.87 & 3.87 & 68.87 & 6.79 & 68.41 & 9.80 & 73.56 & 10.37 & 93.89 & 9.45 & \cellcolor[HTML]{ecf8f1}\underline{85.47} & 8.20 & 104.04 & 10.78 \\
  & PL-VIWO~\cite{zhang2025pl} & 28.84 & 2.27 & \cellcolor[HTML]{ecf8f1}\underline{47.67} & \cellcolor[HTML]{ecf8f1}\underline{3.03} & 47.34 & 6.83 & 65.67 & 6.63 & \cellcolor[HTML]{ecf8f1}\underline{65.96} & 7.78 & 86.63 & \cellcolor[HTML]{ecf8f1}\underline{6.88} & \cellcolor[HTML]{ecf8f1}\underline{73.31} & \cellcolor[HTML]{ecf8f1}\underline{6.98} \\
 \midrule
\cellcolor[HTML]{f3f7fc}VWO & \cellcolor[HTML]{f3f7fc}WOLF &
\cellcolor[HTML]{def3e6}\textbf{11.26} & \cellcolor[HTML]{def3e6}\textbf{1.56} &
\cellcolor[HTML]{def3e6}\textbf{8.37} & \cellcolor[HTML]{def3e6}\textbf{0.65} &
\cellcolor[HTML]{def3e6}\textbf{2.84} & \cellcolor[HTML]{def3e6}\textbf{0.53} &
\cellcolor[HTML]{def3e6}\textbf{14.12} & \cellcolor[HTML]{def3e6}\textbf{0.67} &
\cellcolor[HTML]{def3e6}\textbf{48.01} & \cellcolor[HTML]{def3e6}\textbf{2.06} &
\cellcolor[HTML]{def3e6}\textbf{42.88} & \cellcolor[HTML]{def3e6}\textbf{3.30} &
\cellcolor[HTML]{def3e6}\textbf{19.56} & \cellcolor[HTML]{def3e6}\textbf{1.07} \\
\bottomrule
\multicolumn{10}{l}{\hspace{0.8em}
- indicates that the method failed to complete the sequence due to initialization failure or tracking loss.
}
\end{tabular}%
}
\vspace{-2mm}
\end{table*}

\begin{table*}[t]
\centering
\caption{Evaluation Results in Highway Sequences of Complex Urban Dataset. 
}
\vspace{-1.5mm}
\label{tab:highway}
\resizebox{\textwidth}{!}{%
\begin{tabular}{c|l|cc|cc|cc|cc|cc|cc|cc}
\toprule
 & \multirow{2}{*}{Methods} &
  \multicolumn{2}{c|}{\texttt{urban19} (3.0km)} &
  \multicolumn{2}{c|}{\texttt{urban20} (3.2km)} &
  \multicolumn{2}{c|}{\texttt{urban21} (3.7km)} &
  \multicolumn{2}{c|}{\texttt{urban22} (3.4km)} &
  \multicolumn{2}{c}{\texttt{urban23} (3.4km)} &
  \multicolumn{2}{c}{\texttt{urban24} (4.2km)} &
  \multicolumn{2}{c}{\texttt{urban37} (11.8km)}
  \\
 &  &
  APE$_t$ & APE$_r$ &
  APE$_t$ & APE$_r$ &
  APE$_t$ & APE$_r$ &
  APE$_t$ & APE$_r$ &
  APE$_t$ & APE$_r$ &
  APE$_t$ & APE$_r$ &
  APE$_t$ & APE$_r$ \\ \midrule
\multirow{3}{*}{VIWO}
  & VIW-Fusion~\cite{ztd2021viwo} & 37.57 & 6.80 & 38.65 & 155.40 & 52.86 & 160.25 & 53.05 & 156.0 & 42.28 & 12.00 & 55.88 & 55.12 & 174.87 & 158.55 \\
  & MINS-Mono~\cite{lee2025mins} & 37.19 & 6.02 & 40.67 & 9.39 & 46.33 & 12.67 & \cellcolor[HTML]{ecf8f1}\underline{46.12} & 16.71 & 42.53 & 5.95 & \cellcolor[HTML]{ecf8f1}\underline{47.65} & 36.93 & 197.53 & 24.16 \\
  & PL-VIWO~\cite{zhang2025pl} & \cellcolor[HTML]{ecf8f1}\underline{36.18} & \cellcolor[HTML]{def3e6}\textbf{3.22} & \cellcolor[HTML]{ecf8f1}\underline{36.86} & \cellcolor[HTML]{ecf8f1}\underline{6.74} & \cellcolor[HTML]{ecf8f1}\underline{46.15} & \cellcolor[HTML]{ecf8f1}\underline{6.43} & 49.77 & \cellcolor[HTML]{ecf8f1}\underline{15.80} & \cellcolor[HTML]{ecf8f1}\underline{41.10} & \cellcolor[HTML]{def3e6}\textbf{1.00} & 51.32 & \cellcolor[HTML]{ecf8f1}\underline{24.15} & \cellcolor[HTML]{ecf8f1}\underline{136.04} & \cellcolor[HTML]{ecf8f1}\underline{3.76} \\
 \midrule
\cellcolor[HTML]{f3f7fc}VWO & \cellcolor[HTML]{f3f7fc}WOLF &
\cellcolor[HTML]{def3e6}\textbf{19.39} & \cellcolor[HTML]{ecf8f1}\underline{4.96} &
\cellcolor[HTML]{def3e6}\textbf{11.56} & \cellcolor[HTML]{def3e6}\textbf{2.52} &
\cellcolor[HTML]{def3e6}\textbf{6.86} & \cellcolor[HTML]{def3e6}\textbf{0.97} &
\cellcolor[HTML]{def3e6}\textbf{7.56} & \cellcolor[HTML]{def3e6}\textbf{0.78} &
\cellcolor[HTML]{def3e6}\textbf{10.68} & \cellcolor[HTML]{ecf8f1}\underline{1.23} &
\cellcolor[HTML]{def3e6}\textbf{17.49} & \cellcolor[HTML]{def3e6}\textbf{1.62} &
\cellcolor[HTML]{def3e6}\textbf{35.88} & \cellcolor[HTML]{def3e6}\textbf{1.17} \\
\bottomrule
\end{tabular}%
}
\vspace{-4mm}
\end{table*}

\section{Experiments}
\label{sec:experiment}

\subsection{Dataset}
Most public vehicle datasets lack the wheel-encoder measurements required to evaluate WOLF~\cite{jung2024helipr, kim2025hercules}.
In contrast, the Complex Urban Dataset~\cite{jeong2019complex} provides magnetic rotary encoder measurements and a 3D map suitable for ground-normal evaluation. 
We evaluate WOLF on diverse Complex Urban sequences, including urban routes with pitch variations over speed bumps and yaw changes at intersections, as well as highway routes involving high-speed driving.
To assess generalization across driving conditions and wheel-encoder types, we additionally evaluate on the MSC RAD4R dataset~\cite{choi2023msc}, including rural and nighttime sequences.

\subsection{Experimental Setup}
We compare WOLF against \ac{SOTA} VIO baselines (VINS-Mono~\cite{qin2018vins}, PL-VINS~\cite{fu2020pl}, OpenVINS~\cite{geneva2020openvins}, OKVIS2~\cite{leutenegger2022okvis2}) and VIWO baselines (VIW-Fusion~\cite{ztd2021viwo}, MINS-Mono~\cite{lee2025mins}, PL-VIWO~\cite{zhang2025pl}). All baselines use their official implementations and configurations, with identical calibration and evaluation ranges.
Using Evo~\citep{grupp2017evo}, we report the $\mathrm{SE}(3)$-aligned \ac{APE} RMSE in translation, rotation, and world-$z$ as \ac{APE}$_t$ (\meter), \ac{APE}$_r$ (\degree), and \ac{APE}$_z$ (\meter), respectively. For the wheel-and-ground configuration comparison, we additionally report Relative Position Error, RPE$_t$ and RPE$_z$ as translational and vertical endpoint errors normalized by the traveled distance (\%), averaged over sub-trajectories spanning 10--50\% of each sequence length~\cite{zhang2018tutorial}.
Results for WOLF, the wheel-and-ground configurations, and all ablation variants are averaged over three runs per sequence. Experiments use an Intel Core i9 (64\,GB RAM) and an NVIDIA RTX 5080 GPU.


\begin{figure}[t!]
    \centering
    \includegraphics[trim=0cm 0cm 0cm 0cm, clip, width=\columnwidth]{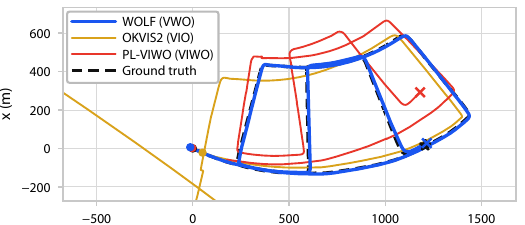}\\[1mm]
    \includegraphics[trim=0cm 0.4cm 0cm 0cm, clip, width=\columnwidth]{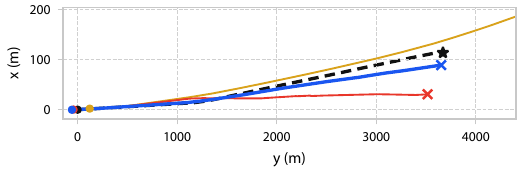}
    \vspace{-6mm}
    \caption{Trajectory comparison after the common rigid alignment on \texttt{urban27} (urban, top) and \texttt{urban21} (highway, bottom).}
    \label{fig:trajectory}
    \vspace{-5mm}
\end{figure}

\subsection{End-to-End Accuracy over VIO and VIWO Systems}

\subsubsection{Complex Urban Dataset}
\label{sec:performance}
\tabref{tab:urban} and \tabref{tab:highway} report end-to-end trajectory accuracy, while \Cref{fig:trajectory} provides qualitative urban and highway trajectories.
Most VIO baselines perform poorly on the urban sequences; on the highway sequences, most lose tracking, so we omit their results from \tabref{tab:highway}. VINS-Mono completes the most urban sequences but often produces \ac{APE}$_t$ exceeding \unit{100}{m}, while OKVIS2 achieves low \ac{APE}$_r$ on the few sequences it completes but diverges on the remaining sequences. Although the VIWO baselines generally outperform VIO, their accuracy varies across sequences. In contrast, WOLF completes all urban and highway sequences and achieves the lowest \ac{APE}$_t$ and \ac{APE}$_r$ on most sequences. Compared with PL-VIWO on the urban sequences,
WOLF reduces the mean \ac{APE}$_t$ and \ac{APE}$_r$ by 64.6\% and 75.6\%, respectively. 
We attribute these gains to supporting-surface geometry,
which stabilizes roll, pitch, and vertical-motion estimation beyond the inertial and wheel measurements available to conventional VIWO systems.


\subsubsection{MSC RAD4R Dataset}
To evaluate generalization to a different wheel-encoder configuration, we test WOLF on the MSC RAD4R dataset. We select rural and nighttime sequences in addition to urban daytime sequences to cover diverse conditions. Because the ground truth of the MSC RAD4R dataset provides positions without orientation, we report only \ac{APE}$_t$ in \tabref{tab:msc}.
As shown in \tabref{tab:msc}, WOLF achieves the lowest \ac{APE}$_t$ on all four sequences and reduces the mean \ac{APE}$_t$ by 50.9\% relative to VIW-Fusion. On the nighttime sequences (\texttt{\_A1}), the VIWO baselines yield 1.5 to 3.1 times higher APE$_t$ than on the daytime sequences, whereas WOLF exhibits only a modest increase. This result suggests that the ground observations provide complementary roll and pitch constraints when visual tracking weakens under low illumination. Overall, these results indicate that WOLF retains its accuracy across different driving environments and under a different wheel-encoder configuration.

\begin{table}[t!]
\centering
\caption{Evaluation Results on an MSC RAD4R Dataset.
}
\vspace{-1.5mm}
\label{tab:msc}
\resizebox{\columnwidth}{!}{%
\begin{tabular}{c|l|cc|cc|c}
\toprule
& \multirow{2}{*}{Methods} &
  \multicolumn{2}{c|}{Urban (0.8km)} &
  \multicolumn{2}{c|}{Rural (2.4km)} &
  \multirow{2}{*}{Mean} \\
& & \texttt{URBAN\_A0} & \texttt{URBAN\_A1} & \texttt{RURAL\_A0} & \texttt{RURAL\_A1} & \\
\midrule

\multirow{4}{*}{VIO}
& VINS-Mono~\cite{qin2018vins}       & 167.86 & 117.17 & 27.44 & 43.29 & 88.94 \\ 
& PL-VINS~\cite{fu2020pl}            & 130.33 & 130.51 & 22.70 & 41.05 & 81.15 \\ 
& OpenVINS~\cite{geneva2020openvins} & - & - & - & - & - \\ 
& OKVIS2~\cite{leutenegger2022okvis2} & - & - & - & - & - \\ 

\midrule

\multirow{3}{*}{VIWO}
& VIW-Fusion~\cite{ztd2021viwo} & 8.01 & \cellcolor[HTML]{ecf8f1}\underline{11.99} & \cellcolor[HTML]{ecf8f1}\underline{9.95} & \cellcolor[HTML]{ecf8f1}\underline{20.00} & \cellcolor[HTML]{ecf8f1}\underline{12.49} \\ 
& MINS-Mono~\cite{lee2025mins}  & 7.72 & 23.73 & 35.90 & 66.29 & 33.41 \\ 
& PL-VIWO~\cite{zhang2025pl}     & \cellcolor[HTML]{ecf8f1}\underline{7.37} & 20.88 & 26.39 & 76.04 & 32.67 \\ 

\midrule

\cellcolor[HTML]{f3f7fc}VWO
& 
\cellcolor[HTML]{f3f7fc}WOLF & 
\cellcolor[HTML]{def3e6}\textbf{3.51} & 
\cellcolor[HTML]{def3e6}\textbf{4.82} & 
\cellcolor[HTML]{def3e6}\textbf{7.94} & 
\cellcolor[HTML]{def3e6}\textbf{8.26} & 
\cellcolor[HTML]{def3e6}\textbf{6.13} \\ 

\bottomrule
\end{tabular}%
}
\vspace{-5mm}
\end{table}

\begin{table*}[t!]
\centering
\caption{
Wheel-and-Ground Configurations on the Complex Urban Dataset. Parentheses give GT-derived slope variation in $^\circ$/km.
}
\vspace{-1.5mm}
\label{tab:wheelmodel}
\setlength{\tabcolsep}{3pt}
\resizebox{\textwidth}{!}{%
\begin{tabular}{l|cccc|cccc|cccc|cccc|cccc|cccc}
\toprule
\multirow{3}{*}{Config.} &
  \multicolumn{12}{c|}{\textbf{Urban}} & \multicolumn{12}{c}{\textbf{Highway}} \\ \cline{2-13}\cline{14-25}
 & \multicolumn{4}{c|}{\texttt{urban27} (22.2)} & \multicolumn{4}{c|}{\texttt{urban29} (19.3)} & \multicolumn{4}{c|}{\texttt{urban38} (30.0)} & \multicolumn{4}{c|}{\texttt{urban19} (11.5)} & \multicolumn{4}{c|}{\texttt{urban21} (9.8)} & \multicolumn{4}{c}{\texttt{urban22} (9.6)} \\
 & APE$_t$ & APE$_z$ & RPE$_t$ & RPE$_z$ & APE$_t$ & APE$_z$ & RPE$_t$ & RPE$_z$ & APE$_t$ & APE$_z$ & RPE$_t$ & RPE$_z$ & APE$_t$ & APE$_z$ & RPE$_t$ & RPE$_z$ & APE$_t$ & APE$_z$ & RPE$_t$ & RPE$_z$ & APE$_t$ & APE$_z$ & RPE$_t$ & RPE$_z$ \\ \midrule
\arm{planar}
& 10.09 & \cellcolor[HTML]{def3e6}\textbf{6.79} & 1.37 & 0.99
& 3.69 & 1.66 & 1.22 & 0.69
& 31.54 & 23.51 & 1.51 & 0.96
& 21.60 & \cellcolor[HTML]{ecf8f1}\underline{1.11} & 5.11 & 0.77
& 7.01 & 0.78 & 1.52 & 0.59
& 10.38 & 0.87 & 1.67 & \cellcolor[HTML]{def3e6}\textbf{0.71} \\
\arm{planar+C}
& 10.68 & 7.94 & 1.20 & 0.83
& 3.55 & \cellcolor[HTML]{def3e6}\textbf{1.38} & 1.21 & 0.59
& \cellcolor[HTML]{ecf8f1}\underline{23.74} & \cellcolor[HTML]{ecf8f1}\underline{18.54} & 1.21 & \cellcolor[HTML]{def3e6}\textbf{0.76}
& 21.97 & 2.59 & 5.08 & \cellcolor[HTML]{ecf8f1}\underline{0.62}
& 7.82 & 0.78 & 1.58 & 0.57
& 7.76 & 0.89 & 1.35 & \cellcolor[HTML]{ecf8f1}\underline{0.73} \\
\midrule
\arm{flat}
& 12.77 & 8.33 & 1.32 & 0.92
& 4.37 & \cellcolor[HTML]{ecf8f1}\underline{1.51} & 1.29 & \cellcolor[HTML]{ecf8f1}\underline{0.52}
& 28.26 & 24.34 & 1.37 & 0.99
& 22.10 & 1.28 & 5.18 & \cellcolor[HTML]{def3e6}\textbf{0.57}
& 7.47 & 1.14 & 1.53 & 0.60
& 8.02 & 1.04 & 1.40 & 0.75 \\
\arm{flat+C}
& \cellcolor[HTML]{ecf8f1}\underline{9.58} & 7.66 & \cellcolor[HTML]{ecf8f1}\underline{1.06} & \cellcolor[HTML]{ecf8f1}\underline{0.71}
& \cellcolor[HTML]{ecf8f1}\underline{2.95} & 2.28 & \cellcolor[HTML]{ecf8f1}\underline{1.11} & 0.66
& 27.51 & 25.44 & 1.25 & 0.97
& 23.62 & \cellcolor[HTML]{def3e6}\textbf{0.85} & 5.23 & 0.65
& 7.26 & \cellcolor[HTML]{ecf8f1}\underline{0.77} & 1.71 & 0.63
& 7.70 & \cellcolor[HTML]{ecf8f1}\underline{0.82} & \cellcolor[HTML]{def3e6}\textbf{1.25} & 0.75 \\
\midrule
\arm{ROSE}
& 10.02 & 7.80 & 1.11 & 0.76
& 4.65 & 3.36 & 1.38 & 0.85
& 31.82 & 30.47 & 1.35 & 1.11
& 20.86 & 1.82 & 5.02 & 0.78
& \cellcolor[HTML]{def3e6}\textbf{6.44} & \cellcolor[HTML]{def3e6}\textbf{0.69} & \cellcolor[HTML]{ecf8f1}\underline{1.50} & 0.71
& \cellcolor[HTML]{def3e6}\textbf{7.33} & 1.56 & 1.52 & 0.90 \\
\arm{ROSE+C}
& 10.46 & 8.67 & 1.10 & 0.79
& 3.71 & 2.48 & 1.26 & 0.79
& 27.02 & 25.12 & \cellcolor[HTML]{ecf8f1}\underline{1.15} & 0.93
& \cellcolor[HTML]{ecf8f1}\underline{20.11} & 1.19 & \cellcolor[HTML]{ecf8f1}\underline{4.77} & 0.67
& 7.20 & 0.85 & \cellcolor[HTML]{def3e6}\textbf{1.40} & \cellcolor[HTML]{ecf8f1}\underline{0.55}
& 8.11 & 1.97 & 1.49 & 0.99 \\
\midrule
\cellcolor[HTML]{f3f7fc}WOLF
& \cellcolor[HTML]{def3e6}\textbf{8.37} & \cellcolor[HTML]{ecf8f1}\underline{6.97} & \cellcolor[HTML]{def3e6}\textbf{0.94} & \cellcolor[HTML]{def3e6}\textbf{0.59}
& \cellcolor[HTML]{def3e6}\textbf{2.84} & \cellcolor[HTML]{def3e6}\textbf{1.38} & \cellcolor[HTML]{def3e6}\textbf{1.03} & \cellcolor[HTML]{def3e6}\textbf{0.42}
& \cellcolor[HTML]{def3e6}\textbf{19.56} & \cellcolor[HTML]{def3e6}\textbf{16.85} & \cellcolor[HTML]{def3e6}\textbf{1.02} & \cellcolor[HTML]{ecf8f1}\underline{0.77}
& \cellcolor[HTML]{def3e6}\textbf{19.39} & 1.93 & \cellcolor[HTML]{def3e6}\textbf{4.62} & 0.68
& \cellcolor[HTML]{ecf8f1}\underline{6.86} & 0.97 & 1.59 & \cellcolor[HTML]{def3e6}\textbf{0.51}
& \cellcolor[HTML]{ecf8f1}\underline{7.56} & \cellcolor[HTML]{def3e6}\textbf{0.62} & \cellcolor[HTML]{ecf8f1}\underline{1.29} & 0.75 \\
\bottomrule
\multicolumn{10}{l}{\hspace{0.8em} "+C" denotes configurations that use the contact residual.
}
\end{tabular}%
}
\vspace{-2mm}
\end{table*}
\providecommand{\hsz}{\fontsize{6.5}{7.8}\selectfont}
\begin{table*}[t!]
\centering
\caption{
Wheel-and-Ground Configurations on the MSC RAD4R Dataset. Parentheses give AHRS-derived slope variation in $^\circ$/km.
}
\vspace{-1.5mm}
\label{tab:msc_wheel}
\setlength{\tabcolsep}{3pt}
\resizebox{\textwidth}{!}{%
\begin{tabular}{l|cccc|cccc|cccc|cccc|cccc|cccc}
\toprule
\multirow{3}{*}{Config.} &
  \multicolumn{12}{c|}{\textbf{Urban}} & \multicolumn{12}{c}{\textbf{Rural}} \\ \cline{2-13}\cline{14-25}
 & \multicolumn{4}{c|}{ \texttt{URBAN\_A0} (55.6)} & \multicolumn{4}{c|}{ \texttt{URBAN\_A1} (50.2)} & \multicolumn{4}{c|}{ \texttt{URBAN\_H0} (29.2)} & \multicolumn{4}{c|}{ \texttt{RURAL\_A0} (36.0)} & \multicolumn{4}{c|}{ \texttt{RURAL\_A1} (38.0)} & \multicolumn{4}{c}{ \texttt{RURAL\_B0} (40.8)} \\
 & APE$_t$ & APE$_z$ & RPE$_t$ & RPE$_z$ & APE$_t$ & APE$_z$ & RPE$_t$ & RPE$_z$ & APE$_t$ & APE$_z$ & RPE$_t$ & RPE$_z$ & APE$_t$ & APE$_z$ & RPE$_t$ & RPE$_z$ & APE$_t$ & APE$_z$ & RPE$_t$ & RPE$_z$ & APE$_t$ & APE$_z$ & RPE$_t$ & RPE$_z$ \\ \midrule
\arm{planar}
& \cellcolor[HTML]{ecf8f1}\underline{3.66} & 1.60 & 2.36 & 0.97
& \cellcolor[HTML]{ecf8f1}\underline{6.35} & \cellcolor[HTML]{ecf8f1}\underline{2.31} & \cellcolor[HTML]{ecf8f1}\underline{3.97} & \cellcolor[HTML]{ecf8f1}\underline{1.35}
& 17.53 & \cellcolor[HTML]{def3e6}\textbf{1.51} & 3.34 & \cellcolor[HTML]{def3e6}\textbf{0.44}
& 8.57 & \cellcolor[HTML]{ecf8f1}\underline{2.74} & 1.77 & \cellcolor[HTML]{ecf8f1}\underline{0.56}
& 13.12 & 5.11 & 2.53 & 1.01
& 8.22 & 2.45 & 2.04 & 0.55 \\
\arm{planar+C}
& 3.73 & \cellcolor[HTML]{ecf8f1}\underline{1.42} & \cellcolor[HTML]{ecf8f1}\underline{2.26} & \cellcolor[HTML]{ecf8f1}\underline{0.86}
& 7.54 & 2.42 & 4.87 & 1.48
& \cellcolor[HTML]{ecf8f1}\underline{17.28} & 1.69 & \cellcolor[HTML]{ecf8f1}\underline{3.20} & 0.51
& \cellcolor[HTML]{ecf8f1}\underline{8.22} & 2.98 & \cellcolor[HTML]{ecf8f1}\underline{1.72} & 0.60
& 11.05 & 4.55 & 2.19 & 0.90
& \cellcolor[HTML]{ecf8f1}\underline{7.87} & \cellcolor[HTML]{ecf8f1}\underline{1.70} & \cellcolor[HTML]{ecf8f1}\underline{1.96} & \cellcolor[HTML]{ecf8f1}\underline{0.40} \\
\midrule
\arm{flat}
& 4.23 & 1.95 & 2.63 & 1.15
& 7.37 & 4.03 & 4.63 & 2.29
& 20.09 & 1.58 & 3.72 & \cellcolor[HTML]{ecf8f1}\underline{0.45}
& 9.33 & 2.90 & 1.92 & 0.59
& 11.30 & 6.47 & 2.37 & 1.31
& 8.70 & 2.75 & 2.13 & 0.62 \\
\arm{flat+C}
& 4.95 & 2.21 & 2.89 & 1.30
& 7.28 & 3.07 & 4.33 & 1.80
& 20.13 & 1.73 & 3.51 & 0.48
& 9.26 & 3.35 & 1.94 & 0.68
& \cellcolor[HTML]{ecf8f1}\underline{9.85} & \cellcolor[HTML]{ecf8f1}\underline{4.49} & \cellcolor[HTML]{ecf8f1}\underline{2.07} & \cellcolor[HTML]{ecf8f1}\underline{0.89}
& 9.33 & 3.02 & 2.16 & 0.66 \\
\midrule
\arm{ROSE}
& 7.10 & 4.62 & 3.92 & 2.65
& 13.12 & 6.89 & 6.86 & 3.89
& 23.56 & 10.01 & 4.70 & 2.77
& 10.98 & 4.65 & 2.20 & 1.07
& 17.34 & 8.85 & 3.46 & 2.21
& 18.20 & 5.42 & 3.76 & 1.55 \\
\arm{ROSE+C}
& 6.75 & 4.54 & 3.78 & 2.60
& 12.74 & 5.44 & 6.61 & 3.09
& 23.48 & 10.45 & 4.71 & 2.91
& 10.32 & 5.82 & 2.23 & 1.32
& 15.41 & 10.60 & 3.34 & 2.50
& 16.69 & 4.87 & 3.48 & 1.42 \\
\midrule
\cellcolor[HTML]{f3f7fc}WOLF
& \cellcolor[HTML]{def3e6}\textbf{3.51} & \cellcolor[HTML]{def3e6}\textbf{0.86} & \cellcolor[HTML]{def3e6}\textbf{2.10} & \cellcolor[HTML]{def3e6}\textbf{0.53}
& \cellcolor[HTML]{def3e6}\textbf{4.82} & \cellcolor[HTML]{def3e6}\textbf{1.19} & \cellcolor[HTML]{def3e6}\textbf{2.72} & \cellcolor[HTML]{def3e6}\textbf{0.76}
& \cellcolor[HTML]{def3e6}\textbf{16.66} & \cellcolor[HTML]{ecf8f1}\underline{1.54} & \cellcolor[HTML]{def3e6}\textbf{2.94} & \cellcolor[HTML]{ecf8f1}\underline{0.45}
& \cellcolor[HTML]{def3e6}\textbf{7.94} & \cellcolor[HTML]{def3e6}\textbf{1.59} & \cellcolor[HTML]{def3e6}\textbf{1.52} & \cellcolor[HTML]{def3e6}\textbf{0.33}
& \cellcolor[HTML]{def3e6}\textbf{8.26} & \cellcolor[HTML]{def3e6}\textbf{2.66} & \cellcolor[HTML]{def3e6}\textbf{1.73} & \cellcolor[HTML]{def3e6}\textbf{0.55}
& \cellcolor[HTML]{def3e6}\textbf{6.35} & \cellcolor[HTML]{def3e6}\textbf{1.58} & \cellcolor[HTML]{def3e6}\textbf{1.48} & \cellcolor[HTML]{def3e6}\textbf{0.37} \\
\bottomrule
\end{tabular}%
}
\vspace{-5mm}
\end{table*}

\subsection{Alternative Wheel-and-Ground Configurations}
\label{sec:wheelmodel}
\tabref{tab:wheelmodel} and \tabref{tab:msc_wheel} compare WOLF with \arm{planar}, \arm{flat}, and \arm{ROSE}~\cite{potokar2024robust} wheel models, each with and without the contact residual. 
To assess both global trajectory accuracy and the relative motion accuracy of each wheel-and-ground configuration, we report RPE$_t$ and RPE$_z$ in addition to \ac{APE}$_t$ and \ac{APE}$_z$.
All three baselines share the same visual frontend and optimization backend, use no ground factors, and model wheel motion independently of ground geometry.
The \arm{planar} model uses only $(\Delta x,\Delta y,\Delta\psi)$, while the \arm{flat} model predicts $\Delta p=[\Delta x,\Delta y,0]^\top$ and $\Delta R=R_z(\Delta\psi)$. \arm{ROSE} uses mean-zero lateral/vertical velocities and roll-pitch rates. 
Each \arm{+contact} configuration adds the cross-time contact residual. WOLF estimates the ground-normal field from the normal residual and uses its spatial derivative to supply the roll-pitch rates in wheel preintegration.
\begin{figure}[t!]
    \centering
    \includegraphics[trim=0.3cm 0.3cm 0.2cm 0.45cm, clip, width=\columnwidth]{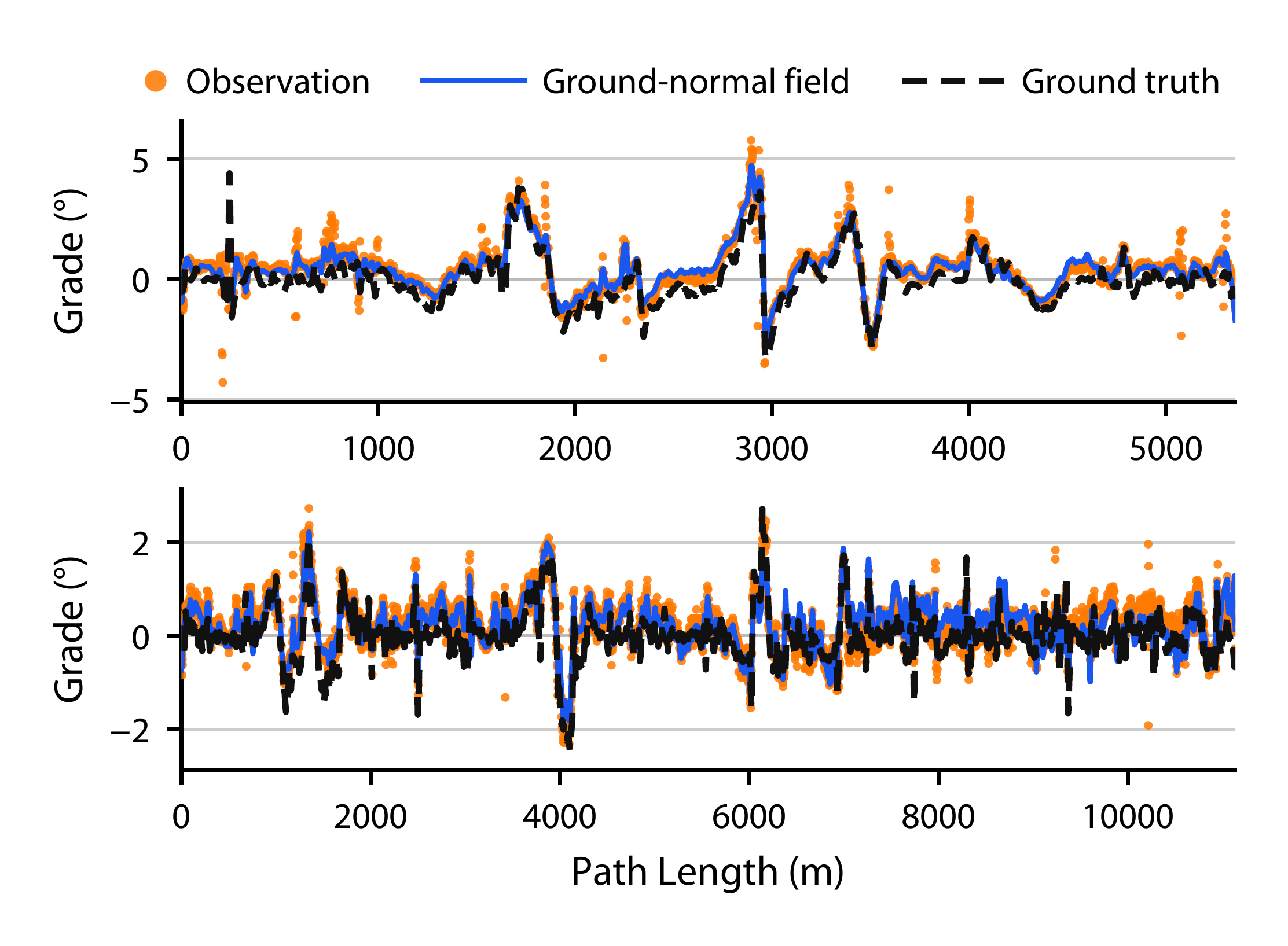}
    \vspace{-6.5mm}
    \caption{Ground grade along \texttt{urban30} (top) and \texttt{urban38} (bottom). The ground-normal field, constrained by the ground observations, follows the ground truth derived from the LiDAR map.}
    \label{fig:ground}
    \vspace{-6.5mm}
\end{figure}
\subsubsection{Complex Urban Dataset}
We select three urban and three highway sequences spanning a range of trajectory lengths and slope variations.
On all three urban sequences, WOLF achieves the lowest \ac{APE}$_t$ and RPE$_t$ and ranks first or second in \ac{APE}$_z$ and RPE$_z$. Averaged over the urban subset, WOLF reduces \ac{APE}$_t$, \ac{APE}$_z$, RPE$_t$, and RPE$_z$ by 19.0\%, 9.5\%, 12.6\%, and 18.3\%, respectively, relative to the second-best configuration for each metric. Adding the contact residual yields inconsistent improvements across wheel models and does not reproduce WOLF's overall performance.
\begin{figure}[t!]
    \centering
    \includegraphics[trim=0.3cm 0.2cm 0.2cm 0.35cm, clip, width=\columnwidth]{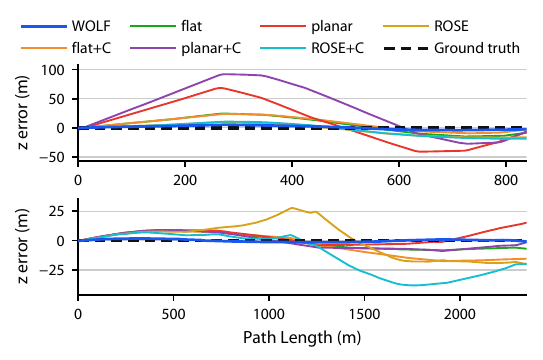}
    \vspace{-6mm}
    \caption{
    Elevation error on \texttt{URBAN\_A0} (top) and \texttt{RURAL\_B0} (bottom) of the MSC RAD4R dataset. +C denotes +contact.}
    \label{fig:zdrift_msc}
    \vspace{-6mm}
\end{figure}
We define slope variation as the accumulated angular change in the smoothed ground-truth body-up direction per kilometer. The urban sequences exhibit 19-30\,\degree/km, whereas the highway sequences exhibit at most 12\,\degree/km. On the nearly flat highway subset, WOLF retains the lowest mean \ac{APE}$_t$ and RPE$_t$, although its advantage is smaller because the planar approximation remains largely valid. 
\Cref{fig:ground} further shows that the proposed ground-normal field remains continuous and accurate despite sparse and noisy observations. Its grade differs from the LiDAR map by RMSE of only 0.60\,\degree and 0.44\,\degree on \texttt{urban30} and \texttt{urban38}, respectively.

\subsubsection{MSC RAD4R Dataset}
As shown in \tabref{tab:msc_wheel}, WOLF achieves the lowest \ac{APE}$_t$ and RPE$_t$ on all six sequences. It also achieves the lowest \ac{APE}$_z$ and RPE$_z$ on five sequences and ranks no worse than second on the remaining sequence. Averaged across all sequences, WOLF reduces \ac{APE}$_t$, \ac{APE}$_z$, RPE$_t$, and RPE$_z$ by 14.6\%, 36.2\%, 22.0\%, and 37.1\%, respectively, compared with the second-best configuration for each metric. 
\Cref{fig:zdrift_msc} shows the vertical error along the path on \texttt{RURAL\_B0} and \texttt{URBAN\_A0}. Each trajectory in the figure is aligned over its first 25\,m. These results show that WOLF generalizes well to a different wheel-encoder configuration.

\subsection{Ablation Study}
We ablate ground-observation and wheel-motion components and examine the effects of depth-backbone capacity, confidence weighting, and monocular depth-model choice.

\subsubsection{WOLF Components}
\label{sec:ablation_channels}
\tabref{tab:component} ablates the contact residual, normal residual, look-ahead association, ground observations, and $\mathrm{SE}(3)$ lift. In the no-look-ahead variant, the ground-normal field is evaluated at the source arc length, and the contact residual is associated with the first subsequent pose that passes the minimum-travel gate. 
The no-ground-observation variant removes both residuals, leaving the field constrained only by its priors and the wheel factor. The no-lift variants replace the lifted wheel factor with the \arm{planar} or \arm{flat} model.
The effects are strongest on the urban pair, which exhibits greater slope variation.
Removing any single ground-observation component increases mean APE$_t$ by 21-28\% and mean APE$_z$ by 19-47\%, while removing both residuals increases these errors by 39\% and 51\%.
Retaining all ground observations but replacing the lift increases mean APE$_t$ and APE$_z$ by 43\% and 36\% for the \arm{planar} model and by 33\% and 25\% for the \arm{flat} model.
On the nearly flat highway pair, removing any ground-observation component also increases both errors, though the increase in APE$_t$ is smaller.
Replacing the lift with the \arm{planar} and \arm{flat} models increases mean APE$_t$ by 1\% and 22\%, respectively, while the \arm{flat} model reduces mean APE$_z$ by 39\%, reflecting the validity of the planar-ground assumption in these sequences. Overall, ground observations and the lifted-wheel formulation provide complementary gains, with no single component accounting for the full improvement.

\begin{table}[t!]
\centering
\caption{Ablation study on WOLF Components.
}
\vspace{-1.5mm}
\label{tab:component}
\resizebox{\columnwidth}{!}{%
\begin{tabular}{l|cc|cc|cc}
\toprule
\multicolumn{7}{c}{\textbf{Urban}} \\
\midrule
\multirow{2}{*}{Configuration} &
  \multicolumn{2}{c|}{\texttt{urban32} (25.9)} & \multicolumn{2}{c|}{\texttt{urban38} (30.0)} & \multicolumn{2}{c}{Mean} \\
 & APE$_t$ & APE$_z$ & APE$_t$ & APE$_z$ & APE$_t$ & APE$_z$ \\ \midrule
w/o contact residual
& 61.43 & 20.85
& 24.64 & \cellcolor[HTML]{ecf8f1}\underline{20.07}
& 43.03 & 20.46 \\
w/o normal residual
& 59.38 & 28.59
& \cellcolor[HTML]{ecf8f1}\underline{22.42} & 21.24
& \cellcolor[HTML]{ecf8f1}\underline{40.90} & 24.91 \\
w/o look-ahead association
& 62.05 & 19.77
& 24.77 & 20.53
& 43.41 & \cellcolor[HTML]{ecf8f1}\underline{20.15} \\
w/o ground observations
& \cellcolor[HTML]{ecf8f1}\underline{57.51} & \cellcolor[HTML]{ecf8f1}\underline{17.59}
& 36.62 & 33.71
& 47.06 & 25.65 \\
w/o $\mathrm{SE}(3)$ lift (planar)
& 65.61 & 20.84
& 30.90 & 25.08
& 48.25 & 22.96 \\
w/o $\mathrm{SE}(3)$ lift (flat)
& 66.42 & 20.94
& 23.37 & 21.55
& 44.90 & 21.24 \\
\midrule
\cellcolor[HTML]{f3f7fc}WOLF
& \cellcolor[HTML]{def3e6}\textbf{48.01} & \cellcolor[HTML]{def3e6}\textbf{17.02}
& \cellcolor[HTML]{def3e6}\textbf{19.56} & \cellcolor[HTML]{def3e6}\textbf{16.85}
& \cellcolor[HTML]{def3e6}\textbf{33.78} & \cellcolor[HTML]{def3e6}\textbf{16.94} \\
\bottomrule
\end{tabular}%
}

\vspace{1mm}
\resizebox{\columnwidth}{!}{%
\begin{tabular}{l|cc|cc|cc}
\toprule
\multicolumn{7}{c}{\textbf{Highway}} \\
\midrule
\multirow{2}{*}{Configuration} &
  \multicolumn{2}{c|}{\texttt{urban19} (11.5)} & \multicolumn{2}{c|}{\texttt{urban21} (9.8)} & \multicolumn{2}{c}{Mean} \\
 & APE$_t$ & APE$_z$ & APE$_t$ & APE$_z$ & APE$_t$ & APE$_z$ \\ \midrule
w/o contact residual
& 21.26 & 2.62
& 7.39 & 0.98
& 14.33 & 1.80 \\
w/o normal residual
& 25.47 & \cellcolor[HTML]{ecf8f1}\underline{1.92}
& 7.53 & 1.17
& 16.50 & 1.55 \\
w/o look-ahead association
& 24.68 & 2.84
& 7.59 & 1.48
& 16.14 & 2.16 \\
w/o ground observations
& 20.31 & 2.23
& 8.01 & 1.48
& 14.16 & 1.85 \\
w/o $\mathrm{SE}(3)$ lift (planar)
& \cellcolor[HTML]{ecf8f1}\underline{20.19} & 3.15
& \cellcolor[HTML]{def3e6}\textbf{6.38} & \cellcolor[HTML]{def3e6}\textbf{0.58}
& \cellcolor[HTML]{ecf8f1}\underline{13.29} & 1.86 \\
w/o $\mathrm{SE}(3)$ lift (flat)
& 24.41 & \cellcolor[HTML]{def3e6}\textbf{1.20}
& 7.54 & \cellcolor[HTML]{def3e6}\textbf{0.58}
& 15.98 & \cellcolor[HTML]{def3e6}\textbf{0.89} \\
\midrule
\cellcolor[HTML]{f3f7fc}WOLF
& \cellcolor[HTML]{def3e6}\textbf{19.39} & 1.93
& \cellcolor[HTML]{ecf8f1}\underline{6.86} & 0.97
& \cellcolor[HTML]{def3e6}\textbf{13.13} & \cellcolor[HTML]{ecf8f1}\underline{1.45} \\
\bottomrule
\end{tabular}%
}
\vspace{-5.5mm}
\end{table}


\subsubsection{Depth Backbone}
We evaluate the ViT-Small, ViT-Large, and ViT-Giant backbones of Metric3Dv2 under identical estimator settings and on the same hardware (\tabref{tab:model_backbone}). ViT-Small achieves the lowest mean APE$_t$ and APE$_z$, whereas ViT-Giant yields the highest errors in both metrics, indicating that increasing backbone capacity does not necessarily improve odometry accuracy. Depth prediction runs asynchronously, so a slower backbone returns fewer predictions within the estimator's window.
The mean processing times for Small, Large, and Giant are 14, 49, and 105\,ms, respectively. Relative to Small, Large and Giant retain 90\% and 68\% as many ground observations for optimization.
We therefore adopt ViT-Small as the default backbone for its superior translational accuracy and faster inference.

\subsubsection{Depth Model and Confidence}
Learned depth-confidence weighting reduces mean APE$_t$ by 16.5\% for Small and 12.2\% for Large relative to uniform weights on the same four sequences (\tabref{tab:model_confidence}). The weighting also reduces mean APE$_z$ by 17.6\% for Small and 12.5\% for Large. We additionally evaluate DA3~\cite{lin2025depth}. The DA3 monocular metric-depth variant (DA3-Metric-Large) exposes no confidence output and is used as an alternative metric-depth input. It obtains 28.54\,m APE$_t$ and 11.51\,m APE$_z$ with uniform weights, demonstrating that the pipeline can also consume an alternative metric-depth prediction.

\begin{table}[t!]
\centering
\caption{Ablation study on the Metric3Dv2 backbone size.
}
\vspace{-1.5mm}
\label{tab:model_backbone}
\resizebox{\columnwidth}{!}{%
\begin{tabular}{lcl|cc|cc|c}
\toprule
\multirow{2}{*}{Backbone} & \multirow{2}{*}{\#Params} & \multirow{2}{*}{Metric} &
  \multicolumn{2}{c|}{Urban} & \multicolumn{2}{c|}{Highway} & \multirow{2}{*}{Mean} \\
 & & & \texttt{urban32} & \texttt{urban38} & \texttt{urban21} & \texttt{urban24} & \\ \midrule
\multirow{2}{*}{ViT-Small} & \multirow{2}{*}{22M} & APE$_t$ & \cellcolor[HTML]{def3e6}\textbf{48.01} & \cellcolor[HTML]{def3e6}\textbf{19.56} & \cellcolor[HTML]{def3e6}\textbf{6.86} & \cellcolor[HTML]{def3e6}\textbf{17.49} & \cellcolor[HTML]{def3e6}\textbf{22.98} \\
& & APE$_z$ & \cellcolor[HTML]{def3e6}\textbf{17.02} & \cellcolor[HTML]{def3e6}\textbf{16.85} & 0.97 & \cellcolor[HTML]{def3e6}\textbf{3.42} & \cellcolor[HTML]{def3e6}\textbf{9.57} \\
\midrule
\multirow{2}{*}{ViT-Large} & \multirow{2}{*}{306M} & APE$_t$ & 68.07 & \cellcolor[HTML]{ecf8f1}\underline{20.29} & \cellcolor[HTML]{ecf8f1}\underline{7.19} & \cellcolor[HTML]{ecf8f1}\underline{21.81} & \cellcolor[HTML]{ecf8f1}\underline{29.34} \\
& & APE$_z$ & \cellcolor[HTML]{ecf8f1}\underline{20.75} & \cellcolor[HTML]{ecf8f1}\underline{18.83} & \cellcolor[HTML]{def3e6}\textbf{0.90} & 3.78 & \cellcolor[HTML]{ecf8f1}\underline{11.07} \\
\midrule
\multirow{2}{*}{ViT-Giant} & \multirow{2}{*}{1011M} & APE$_t$ & \cellcolor[HTML]{ecf8f1}\underline{66.75} & 26.31 & 7.78 & 24.92 & 31.44 \\
& & APE$_z$ & 21.23 & 24.05 & \cellcolor[HTML]{ecf8f1}\underline{0.91} & \cellcolor[HTML]{ecf8f1}\underline{3.66} & 12.46 \\
\bottomrule
\end{tabular}%
}
\vspace{-1mm}
\end{table}

\begin{table}[t!]
\centering
\caption{
Ablation Study on Depth Model and Confidence.
}
\vspace{-1.5mm}
\label{tab:model_confidence}
\resizebox{\columnwidth}{!}{%
\begin{tabular}{lcl|cc|cc|c}
\toprule
\multirow{2}{*}{Depth Model} & \multirow{2}{*}{Conf.} & \multirow{2}{*}{Metric} &
  \multicolumn{2}{c|}{Urban} & \multicolumn{2}{c|}{Highway} & \multirow{2}{*}{Mean} \\
 & & & \texttt{urban32} & \texttt{urban38} & \texttt{urban21} & \texttt{urban24} & \\ \midrule
\multirow{4}{*}[-0.5\dimexpr\aboverulesep+\belowrulesep\relax]{Metric3Dv2-Small} & \multirow{2}{*}{$\checkmark$} & APE$_t$ & \cellcolor[HTML]{def3e6}\textbf{48.01} & 19.56 & \cellcolor[HTML]{def3e6}\textbf{6.86} & \cellcolor[HTML]{def3e6}\textbf{17.49} & \cellcolor[HTML]{def3e6}\textbf{22.98} \\
& & APE$_z$ & \cellcolor[HTML]{def3e6}\textbf{17.02} & \cellcolor[HTML]{ecf8f1}\underline{16.85} & 0.97 & \cellcolor[HTML]{def3e6}\textbf{3.42} & \cellcolor[HTML]{def3e6}\textbf{9.57} \\
\cmidrule(l){2-8}
& \multirow{2}{*}{$\times$} & APE$_t$ & \cellcolor[HTML]{ecf8f1}\underline{63.69} & \cellcolor[HTML]{def3e6}\textbf{17.94} & \cellcolor[HTML]{ecf8f1}\underline{7.14} & 21.25 & \cellcolor[HTML]{ecf8f1}\underline{27.51} \\
& & APE$_z$ & 25.46 & \cellcolor[HTML]{def3e6}\textbf{16.26} & \cellcolor[HTML]{def3e6}\textbf{0.67} & 4.04 & 11.61 \\
\midrule
\multirow{4}{*}[-0.5\dimexpr\aboverulesep+\belowrulesep\relax]{Metric3Dv2-Large} & \multirow{2}{*}{$\checkmark$} & APE$_t$ & 68.07 & 20.29 & 7.19 & 21.81 & 29.34 \\
& & APE$_z$ & \cellcolor[HTML]{ecf8f1}\underline{20.75} & 18.83 & 0.90 & \cellcolor[HTML]{ecf8f1}\underline{3.78} & \cellcolor[HTML]{ecf8f1}\underline{11.07} \\
\cmidrule(l){2-8}
& \multirow{2}{*}{$\times$} & APE$_t$ & 80.99 & 25.19 & 7.69 & \cellcolor[HTML]{ecf8f1}\underline{19.87} & 33.43 \\
& & APE$_z$ & 23.34 & 22.60 & \cellcolor[HTML]{ecf8f1}\underline{0.87} & \cellcolor[HTML]{ecf8f1}\underline{3.78} & 12.65 \\
\midrule
\multirow{2}{*}{DA3-Large} & \multirow{2}{*}{-} & APE$_t$ & 67.25 & \cellcolor[HTML]{ecf8f1}\underline{18.97} & 7.86 & 20.08 & 28.54 \\
& & APE$_z$ & 24.08 & 17.09 & 0.98 & 3.92 & 11.51 \\
\bottomrule
\end{tabular}%
}
\vspace{-3mm}
\end{table}

\begin{figure}[t!]
    \centering
    \includegraphics[width=\columnwidth]{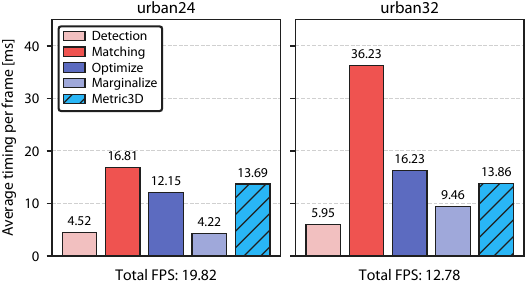}
    \vspace{-6mm}
    \caption{Average runtime of WOLF in ms per frame.}
    \label{fig:runtime}
    \vspace{-6mm}
\end{figure}

\subsection{Runtime Analysis}
\Cref{fig:runtime} reports the average per-frame runtime of each component on the Complex Urban Dataset. Our multi-threaded architecture decouples depth inference from the visual frontend and real-time optimization.
Metric3D therefore runs asynchronously in a separate process, reducing its impact on per-frame latency.
For clarity, the bars show the dominant computational stages, while the remaining per-frame time covers publishing, image loading, ground-observation and wheel processing.
WOLF processes the highway sequence \texttt{urban24} at 19.82\,FPS and the urban sequence \texttt{urban32} at 12.78\,FPS, with end-to-end output latencies of 46.3\,ms and 68.8\,ms, respectively.
This difference mainly stems from the higher driving speed in the highway sequence, which yields fewer 3D-2D correspondences per frame (240 versus 345). Consequently, the largest timing difference occurs in visual matching, which requires 16.81\,ms on \texttt{urban24} and 36.23\,ms on \texttt{urban32}. The larger correspondence set in \texttt{urban32} also increases the optimization and marginalization times. Nevertheless, WOLF achieves mean processing rates of 13.2\,Hz and 19.9\,Hz across the seven urban and seven highway sequences, respectively, demonstrating real-time operation at a camera input rate of 10\,Hz.

\section{Conclusion}
\label{sec:conclusion}

In this paper, we present WOLF, a monocular visual-wheel odometry system that incorporates the observed ground geometry into $\mathrm{SE}(3)$ wheel preintegration. From each depth patch, WOLF derives a ground normal, a look-ahead offset, and a plane offset. 
The ground normal constrains a spatially varying normal field, whose path derivative lifts wheel increments, while the plane offset provides a cross-time contact residual.
On public datasets, WOLF achieves the lowest translational error among the evaluated VIO and
VIWO systems while operating in real time. Within a common estimator, WOLF reduces the mean RPE$_z$ by 18.3\% on the evaluated urban sequences of the Complex Urban Dataset, relative to the best alternative. 
These gains demonstrate that incorporating ground observations into wheel integration mitigates the errors caused by the planar assumption of the baselines.



\balance
\small
\bibliographystyle{IEEEtranN} 
\bibliography{string-short,references}

\end{document}